\documentclass{article}

\usepackage{microtype}
\usepackage{graphicx}
\usepackage{subcaption}
\usepackage{booktabs} 

\usepackage{hyperref}

\usepackage[preprint]{icml2027}

\usepackage{amsmath}
\usepackage{amssymb}
\usepackage{mathtools}
\usepackage{amsthm}

\usepackage[capitalize,noabbrev]{cleveref}

\theoremstyle{plain}

\theoremstyle{definition}

\theoremstyle{remark}

\usepackage[textsize=tiny]{todonotes}

\icmltitlerunning{VLMotion}

\begin{document}

\twocolumn[
  \icmltitle{VLMotion: Geometry-Grounded Foundation-Model Planning for Training-Free Robotic Manipulation}



  \icmlsetsymbol{equal}{*}

  \begin{icmlauthorlist}
    \icmlauthor{Yichen Liu}{equal,yyy,comp}
    \icmlauthor{Guoqing Ma}{equal,yyy,comp}
    \icmlauthor{Yuming Dai}{yyy,comp}
    \icmlauthor{Canyang zhao}{yyy,sch}
    \icmlauthor{Ziheng Li}{yyy,sch}
    \icmlauthor{Pengcheng Pan}{yyy,sch}
    \icmlauthor{Shan Yu}{yyy,comp,sch,br}
  \end{icmlauthorlist}
    \icmlcorrespondingauthor{Shan Yu}{shan.yu@nlpr.ia.ac.cn}
    \icmlaffiliation{yyy}{Institute of Automation, Chinese Academy of Sciences, Beijing, China.}
  \icmlaffiliation{comp}{School of Future Technology, University of Chinese Academy of Sciences, Beijing, China.}
  \icmlaffiliation{sch}{ School of Artificial Intelligence, University of Chinese Academy of Sciences, Beijing, China.}
  \icmlaffiliation{br}{State Key Laboratory of Brain Cognition and Brain-inspired Intelligence Technology}

  \icmlkeywords{Machine Learning, ICML}

  \vskip 0.3in
]



\printAffiliationsAndNotice{\icmlEqualContribution}

   \begin{abstract}
    Pretrained vision--language models (VLMs) are increasingly used as training-free, closed-loop agents for
    language-conditioned robotic manipulation, yet acting reactively step by step from global 2D views leaves them with weak
    3D spatial grounding, limited detail near contact regions, and repeated trial-and-error retries. We present
    \textbf{VLMotion}, a training-free, plug-and-play framework that shifts frozen closed-loop VLM agents from reactive
    control to \emph{plan-guided closed-loop refinement} without robot demonstrations, policy training, or parameter
    updates. First, a single VLM call conditioned on embodiment rules, zero-shot task memory, and calibrated RGB-D scene
    grounding produces a verified initial 3D trajectory plan that guides execution as an editable geometric reference rather
    than an open-loop commitment. Second, to refine actions near contact regions, \emph{Active Visual Focus} turns focus
    intent emitted alongside each action into a visibility-scored local crop via calibrated 3D-to-2D projection with zero
    extra VLM calls, supported by cold-start fallback and lightweight grasp-triggered keypoint updates. Evaluated across 142
    tasks on three benchmarks, VLMotion consistently improves success over native closed-loop VLM agents on fixed-base
    bimanual manipulation in RoboTwin~2.0 (\textbf{[+5.2]} points) and RoboDojo (\textbf{[+2.4]} points) as well as mobile
    single-arm manipulation in RoboCasa365 (RoboCasa365 97.2\% / 97.5\%), alongside real-robot trials. Ablations show that
    language-steered active focusing outperforms passive plan-only cropping with fewer turns and tokens, while closed-loop
    visual feedback enables recovery from imperfect initial plans.
    \end{abstract}

    \section{Introduction}

    \begin{figure}[t]
    \centering
    \includegraphics[width=\columnwidth]{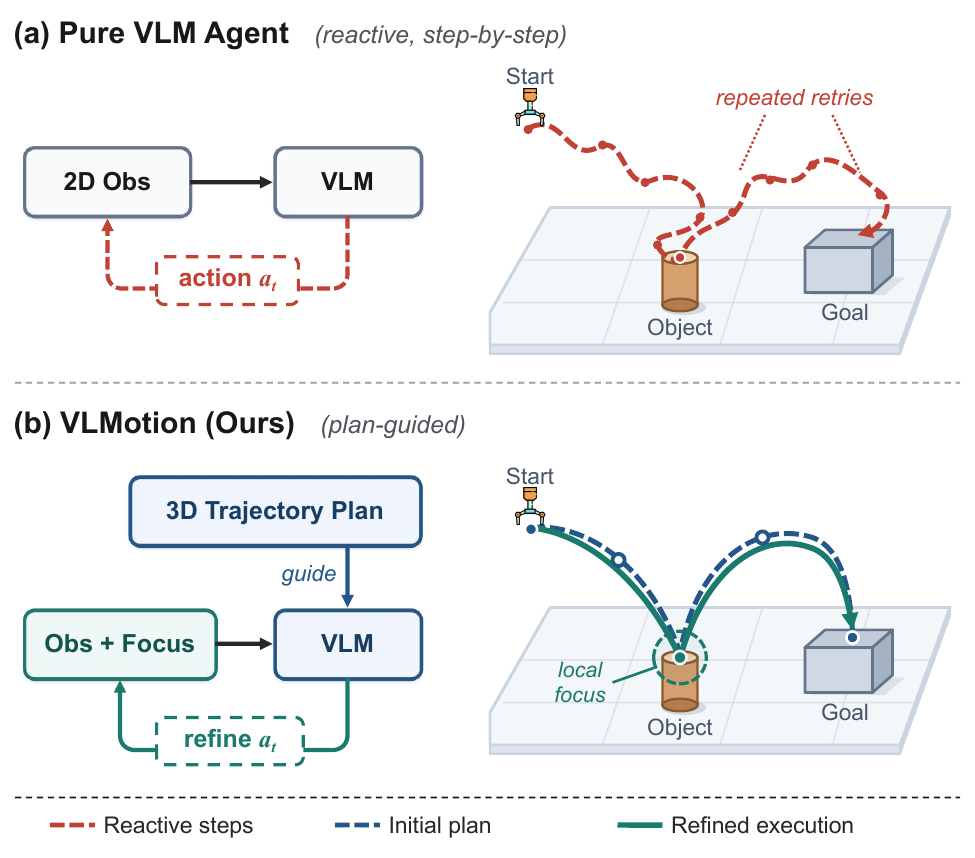}
    \caption{\textbf{Reactive step-by-step control vs.\ plan-guided closed-loop refinement.}
    (a)~\textbf{Pure VLM agents} act reactively step by step from global 2D observations alone, suffering from depth
    ambiguity and repeated retries without a global geometric roadmap or close-up contact view.
    (b)~\textbf{VLMotion (Ours)} first lifts a single VLM call into an editable initial 3D trajectory plan (\textit{blue
    dashed}) to guide execution, then refines actions $a_t$ (\textit{green solid}) in closed loop with zero-extra-call local
    visual focus around contact regions.}
    \label{fig:intro_paradigm}
    \end{figure}

    \begin{figure*}[t]
    \centering
    \includegraphics[width=\textwidth]{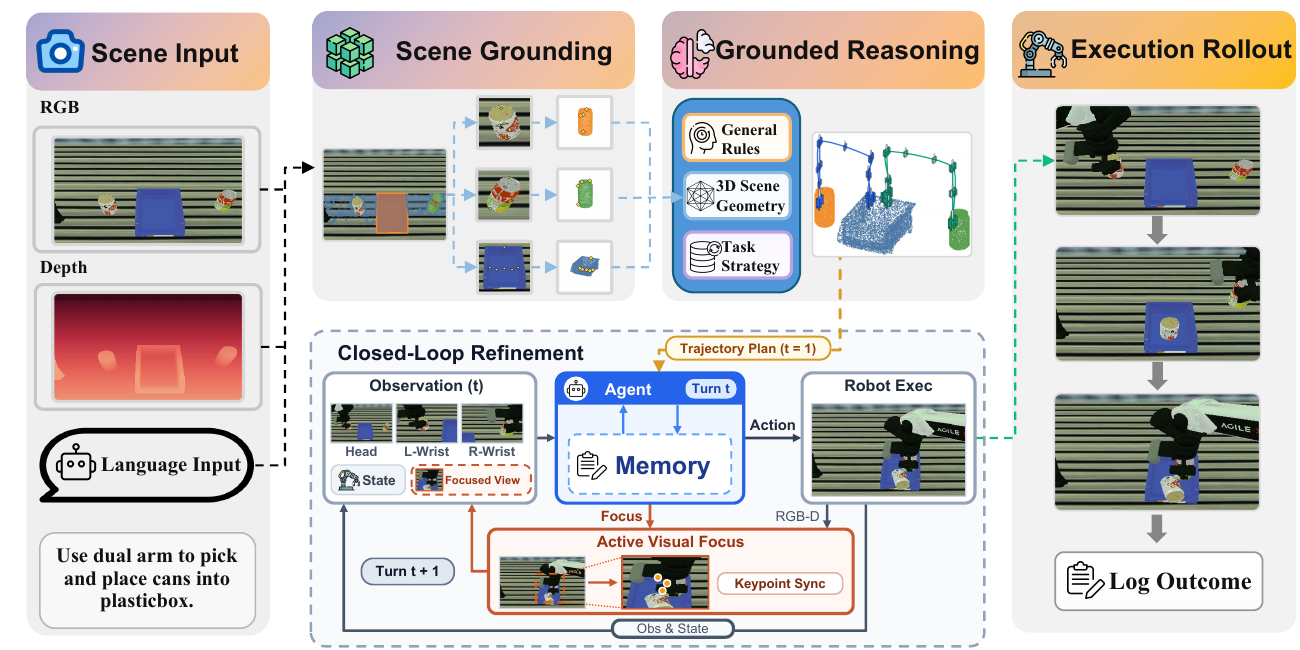}
    \caption{\textbf{Overview of VLMotion.}
    Given calibrated RGB-D input and a language instruction, \emph{Scene Grounding} extracts segmented objects and 3D
    geometry. \emph{Grounded Reasoning} combines general rules, 3D geometry, and zero-shot task strategy in a single VLM
    call to produce an initial 3D trajectory plan ($t=1$). During \emph{Closed-Loop Refinement}, the frozen agent emits both
    actions and focus intent; \emph{Active Visual Focus} projects the target into live RGB-D cameras, updates moved
    keypoints upon grasp transitions (\emph{Keypoint Sync}), and supplies a high-resolution \emph{Focused View} for the next
    turn without extra VLM calls.}
    \label{fig:overview}
    \end{figure*}

    Language-conditioned robotic manipulation requires translating semantic instructions into precise physical motion.
    Vision--language--action (VLA) policies map observations and language directly to robot
    actions~\citep{zitkovich2023rt,kim2024openvla}, but they depend on large robot demonstration datasets and generalize
    poorly across new tasks or embodiments. Training-free methods instead apply pretrained vision--language models (VLMs)
    directly at test time without collecting demonstrations or updating policy parameters.

    Existing training-free methods fall into two paradigms with complementary limitations. Open-loop geometry-grounded
    planners such as VoxPoser, MOKA, and ReKep convert instructions into 3D value maps, keypoints, or waypoint constraints
    before execution~\citep{huang2023voxposer,liu2024moka,huang2024rekep}, providing global metric structure but lacking
    online feedback to recover from contact drift, occlusion, or grasp slips. Conversely, closed-loop VLM agents act
    iteratively from multi-view images~\citep{zhou2026large,wang2026auriga}, enabling error recovery, yet operate in a
    \emph{reactive, step-by-step} manner (Figure~\ref{fig:intro_paradigm}a): mapping global 2D observations directly into
    local actions without a global geometric roadmap. This reactive step-by-step control suffers from two coupled
    bottlenecks: weak 3D spatial grounding from 2D views alone, which leads to myopic trial-and-error and repeated retries
    across the workspace, and perceptual myopia near contact regions, where global views lack sub-centimeter detail while
    extra VLM zooming calls~\citep{wu2024v,shao2024visual} add latency and reasoning overhead.

    To bridge these two paradigms, we introduce \textbf{VLMotion}, a training-free, plug-and-play framework that shifts
    frozen closed-loop VLM agents from reactive step-by-step control to \emph{plan-guided closed-loop refinement}
    (Figure~\ref{fig:intro_paradigm}b and Figure~\ref{fig:overview}). Here, \emph{training-free} means no task-specific
    demonstrations, policy training, test-time parameter updates, or privileged simulator states. VLMotion addresses both
    bottlenecks with two tightly coupled modules. First, to replace reactive trial-and-error with global geometric guidance,
    a \emph{grounded 3D trajectory plan} is produced from a single VLM call conditioned on embodiment rules, zero-shot task
    memory inferred solely from public task descriptions (always overridden by live visual and depth evidence), and
    segmented overlays, then lifted via calibrated RGB-D into a verified initial trajectory that guides execution as an
    editable geometric reference rather than an open-loop commitment. Second, to refine actions precisely near contact
    regions, \emph{Active Visual Focus} turns focus intent emitted alongside the agent's action into a visibility-scored
    local crop (\emph{Focused View}) via calibrated 3D-to-2D projection with zero extra VLM calls, using plan-landmark
    fallback at cold start and lightweight grasp-triggered keypoint updates. Together, global trajectory guidance and active
    local perception enable smooth, goal-directed execution while preserving full closed-loop adaptability.

    Because VLMotion leaves the agent's control interface unchanged, it transfers directly across embodiments. We evaluate
    it across three benchmarks totaling 142 tasks: fixed-base bimanual manipulation on RoboTwin~2.0 (50 tasks) and RoboDojo
    (42 tasks), and mobile single-arm manipulation on RoboCasa365 (50 tasks), alongside real-robot trials. VLMotion improves
    success over native closed-loop VLM agents by \textbf{[+5.2]}, \textbf{[+2.4]}, and \textbf{[+X.X]} points on the three
    benchmarks, respectively. Ablations show that language-steered active focusing outperforms passive plan-only cropping
    with fewer crops and tokens, and that closed-loop visual feedback enables recovery even from imperfect initial 3D plans.

    \noindent\textbf{Our contributions are threefold:}
    \begin{itemize}
        \item \textbf{Plan-guided 3D trajectory generation for closed-loop agents.} A single-call 2D-to-3D module built from
        embodiment rules, zero-shot task memory, and calibrated scene grounding that provides an editable metric 3D
        trajectory reference, shifting closed-loop control from reactive trial-and-error to globally guided refinement.
        \item \textbf{Zero-extra-call Active Visual Focus.} A perceptual mechanism that converts in-turn focus intent into
        calibrated, visibility-scored local crops near contact regions without extra VLM calls, paired with cold-start
        fallback and grasp-triggered keypoint updates.
        \item \textbf{Cross-embodiment evaluation and analysis.} Plug-and-play validation across fixed-base bimanual and
        mobile single-arm embodiments over 142 tasks on three benchmarks plus real-robot trials, analyzing active versus
        passive focusing, plan-perturbation robustness, and failure modes.
    \end{itemize}

\section{Related Work}

\subsection{Generalist Vision--Language--Action Policies}
Large-scale robot pretraining has enabled generalist vision--language--action (VLA) policies that map visual observations and language instructions directly to low-level actions. RT-2 represents actions
as language tokens through web-and-robot co-finetuning \citep{zitkovich2023rt}, while Octo and OpenVLA learn transferable policies from heterogeneous robot trajectories
\citep{team2024octo,kim2024openvla}. $\pi_0$, RDT-1B, and $\pi_{0.5}$ further improve continuous control and open-world generalization via flow matching, diffusion modeling, and heterogeneous
supervision \citep{black2024pi_0,liu2025rdt,intelligence2025pi_}. Other work adds explicit intermediate structure, including 3D positional encodings in SpatialVLA \citep{qu2025spatialvla}, visual or
embodied reasoning traces in CoT-VLA and Embodied CoT \citep{zhao2025cot,zawalski2024robotic}, and state--action traces in TraceVLA \citep{zheng2025tracevla}. Despite their progress, these methods
remain learned policies whose generalization depends on robot demonstration coverage. VLMotion instead keeps pretrained VLMs frozen at test time, augmenting closed-loop control with grounded 3D planning
and active local perception without demonstrations or policy adaptation.

\subsection{Geometry-Grounded Foundation-Model Planning}
Foundation models have also been deployed as high-level planners rather than end-to-end visuomotor policies. SayCan grounds language plans in learned skill affordances \citep{ahn2022can}, Inner
Monologue incorporates textual feedback for replanning \citep{huang2022inner}, and Code as Policies generates executable programs over predefined perception and control APIs \citep{liang2023code}.
Geometry-grounded approaches further bridge language and metric space: VoxPoser composes 3D value maps \citep{huang2023voxposer}, MOKA maps open-world tasks to 2D keypoints and motion waypoints
\citep{liu2024moka}, ReKep optimizes trajectories under semantic keypoint constraints \citep{huang2024rekep}, RoboPoint predicts spatial affordances via point grounding \citep{yuan2024robopoint}, and
GeneralVLA couples affordance perception and 3D path generation with learned low-level control \citep{ma2026generalvla}. Unlike open-loop geometric planners that commit to an initial 3D plan without
online visual feedback, VLMotion lifts a single VLM call into a verified initial 3D trajectory plan and supplies it to a closed-loop agent as an editable reference.

\subsection{Closed-Loop Embodied VLM Agents}
Recent work applies pretrained VLMs directly in closed-loop perception--action loops to support online error recovery. ViLa plans sequentially from visual observations \citep{hu2023look}, PIVOT
iteratively refines spatial action proposals via visual prompting \citep{nasiriany2024pivot}, and Manipulate-Anything and ReplanVLM verify subgoal progress and replan upon execution errors
\citep{duan2024manipulate,mei2024replanvlm}; AHA further fine-tunes a VLM specifically for failure detection and reasoning \citep{duan2024aha}. Other robotic planners expand test-time compute through
iterative critique \citep{feng2025reflective} or semantic search inside a reconstructed physics simulator \citep{xu2025embodied}. However, frozen closed-loop VLM agents acting purely from global 2D
images still struggle with metric 3D grounding and contact-region occlusion, while iterative critique or simulator search adds substantial overhead. VLMotion equips closed-loop agents with an initial
metric 3D plan and calibrated local views without extra planning rollouts or reconstructed simulators.

\subsection{Active Visual Perception and Task Memory}
Fine-grained visual reasoning in VLMs often benefits from active zooming and localized inspection. V* introduces guided visual search for high-resolution details \citep{wu2024v}, Visual CoT pairs
intermediate reasoning with region-of-interest cropping \citep{shao2024visual}, ZoomEye performs hierarchical zooming over image patches \citep{shen2025zoomeye}, and DeepEyes trains zoom-and-crop
behavior with reinforcement learning \citep{zheng2026deepeyes}. Because these approaches invoke extra VLM inference passes or require specialized training on 2D images, they incur high latency in
multi-turn robot control. VLMotion instead turns the agent's in-turn focus intent into visibility-scored crops via calibrated 3D-to-2D projection at zero extra VLM calls. Complementing perception, prior
embodied systems use memory to retain task knowledge across episodes, including multimodal experience retrieval in RoboMP$^2$ \citep{lv2024robomp}, learned working and cognitive memories in MemoryVLA
\citep{shi2025memoryvla}, and demonstration-derived soft prompts in MAP-VLA \citep{li2025map}. Rather than storing demonstrations or learned latent states, VLMotion synthesizes zero-shot task memory
solely from public task descriptions and enforces that live visual and depth evidence always overrides memory.

    \section{VLMotion}
    \label{sec:method}

    \subsection{Problem Formulation}
    \label{sec:problem}

    We study training-free, language-conditioned robotic manipulation without task-specific demonstrations, policy optimization, test-time parameter updates, or privileged simulator states. At closed-loop
    turn $t$, a frozen vision--language agent receives a natural-language instruction $L$, a calibrated multi-view RGB-D observation
    \begin{equation}
    O_t = \left\{\left(I_t^{(c)},\, D_t^{(c)},\, K_t^{(c)},\, E_t^{(c)}\right)\right\}_{c \in \mathcal{C}},
    \label{eq:obs}
    \end{equation}
    comprising the RGB image $I_t^{(c)}$, metric depth $D_t^{(c)}$, intrinsics $K_t^{(c)}$, and camera-to-world extrinsics $E_t^{(c)}$ for each view $c \in \mathcal{C}$, together with measured
    proprioception $s_t = (\{(T_t^{(i)}, g_t^{(i)})\}_{i=1}^{N_a},\, b_t)$, where $T_t^{(i)} \in SE(3)$ and $g_t^{(i)} \in [0,1]$ denote the tool-center-point (TCP) pose and gripper opening of arm $i$, and
    $b_t = (x_t, y_t, \psi_t)$ is the base pose (fixed for tabletop platforms).

    As illustrated in Figure~\ref{fig:overview}, VLMotion augments a frozen closed-loop vision--language agent with two components: (1)~a \emph{grounded 3D trajectory plan} lifted from VLM-predicted 2D
    landmarks, and (2)~\emph{closed-loop refinement} with \emph{Active Visual Focus} that requires no extra VLM calls. Rather than executing the initial plan open-loop, the agent uses it as a geometric
    reference during multi-turn visual feedback control.

    \subsection{Grounded 3D Trajectory Plan}
    \label{sec:plan}

    \paragraph{Structured Planning Context.}
    VLMotion combines three sources of planning context: (i)~task-agnostic embodiment and physical rules $M_{\mathrm{gen}}$, specifying coordinate frames, workspace limits, action conventions, and clearance
    guidelines (e.g., standard vertical lifts on open tabletops versus low lifts with horizontal extraction inside confined cavities); (ii)~zero-shot task memory $M_{\mathrm{task}} = (m_{\mathrm{approach}},
    m_{\mathrm{control}}, m_{\mathrm{finish}})$, summarizing qualitative approach, contact control, and completion guidance synthesized solely from public task descriptions without demonstrations or
    rollouts, subject to an explicit rule that live RGB-D observations always override memory; and (iii)~calibrated scene grounding $M_{\mathrm{geo}}$, where a frozen segmentation model produces
    deduplicated, numbered candidate masks overlaid on the planning view(s) without modifying the raw RGB inputs.

    \paragraph{2D-to-3D Trajectory Generation.}
    Rather than asking the VLM to predict numerical 6-DoF coordinates directly, we prompt it once with $(L, M_{\mathrm{gen}}, M_{\mathrm{task}}, M_{\mathrm{geo}}, s_t)$ to specify 2D object landmarks
    (surface points or container rims) and an ordered sequence of manipulation steps (grasp, move, place, and release, plus bimanual grasp and handoff on dual-arm robots). Using the calibrated depth
    observation $(D_t^{(c)}, K_t^{(c)}, E_t^{(c)})$, we lift each 2D landmark into 3D world coordinates, shifting boundary points to nearby smooth pixels inside the corresponding object mask when depth is
    noisy or discontinuous. After a grasp step, held objects are tracked as rigid bodies relative to the gripper to obtain the 6-DoF end-effector waypoints $\mathcal{P}$ and 3D keypoints $\mathcal{K}_0$.
    Finally, geometric checks verify depth validity, mask consistency, and pose feasibility. If a check fails, the error is returned to the VLM for at most one retry on the same observation; if it still
    fails, the agent proceeds directly without an initial trajectory plan.

    \subsection{Closed-Loop Refinement with Active Visual Focus}
    \label{sec:closed_loop}

    Conditioned on the initial trajectory plan $\mathcal{P}$, global multi-view images, measured proprioception $s_t$, and compact episode memory (scratchpad notes and recent action history), the frozen VLM
    agent executes bounded native action chunks at each turn $t$. For coupled arm--gripper commands, arrival is verified from measured end-effector poses at the end of arm motion, whereas the next visual
    observation is captured after gripper settling; separating motion verification from post-grasp observation prevents stale visual feedback and missed slip events across arms.

    \paragraph{Active Visual Focus.}
    Global views often lack sub-centimeter resolution near contact regions, yet making separate VLM calls for visual cropping adds substantial latency. VLMotion therefore attaches at most one
    high-resolution local crop (\emph{Focused View}) to the \emph{same} agent turn via deterministic 3D$\rightarrow$2D projection. Target 3D anchors are resolved in three steps: (1)~from the agent's
    explicit focus intent in the previous turn; (2)~falling back to the active landmark in $\mathcal{P}$ during turn-1 cold start or when intent is missing or unresolved (if consistent with current arm
    state); and (3)~omitting the crop when no valid target lies in view. Projecting the target and fingertip anchors into every live camera $c \in \mathcal{C}$ via $(K_t^{(c)}, E_t^{(c)})$, VLMotion selects
    the best view by scoring candidate crops:
    \begin{equation}
    \begin{aligned}
    S(c) &= w_{\mathrm{vis}}\,\mathbb{I}[\mathrm{vis}(c)] + w_{\mathrm{wrist}}\,\mathbb{I}[c = \mathrm{wrist}] \\
         &\quad + w_{\mathrm{cov}}\,\mathrm{cov}(c) + w_{\mathrm{fp}}\,\mathrm{fp}(c),
    \end{aligned}
    \label{eq:roi_score}
    \end{equation}
    combining depth-checked target visibility, wrist-camera preference, end-effector coverage, and projected footprint. Near-contact crops are retained under partial occlusion alongside explicit visibility
    flags and measured 3D target-to-gripper offsets. To keep 3D anchors accurate without per-turn segmentation or external point trackers, keypoints on grasped objects move with the gripper via rigid
    attachment and undergo lightweight appearance-and-depth verification upon grasp or handoff transitions, deactivating unverified anchors to prevent misleading crops.

\section{Experiments}
    \label{sec:experiments}

    \subsection{Experimental Setup}
    \label{sec:exp_setup}

    \paragraph{Benchmarks and Evaluation Protocol.}
    We evaluate VLMotion across three manipulation benchmarks totaling 142 tasks across two distinct robot embodiments:
    (i)~\textbf{RoboTwin~2.0 (Hard)}~\citep{chen2025robotwin} (50 fixed-base bimanual tasks under randomized hard configurations),
    (ii)~\textbf{RoboDojo}~\citep{chen2026robodojo} (42 fixed-base bimanual tasks evaluated in the RoboDawn environment), and
    (iii)~\textbf{RoboCasa365}~\citep{nasiriany2026robocasa365} (50 mobile single-arm tasks following the official leaderboard protocol).
    Every task is evaluated over 5 random seeds (250 episodes on RoboTwin~2.0, 210 on RoboDojo, and 250 on RoboCasa365), with a budget of at most 100 agent turns per episode.
    RoboTwin~2.0 and RoboDojo provide calibrated multi-view RGB-D observations, whereas RoboCasa365 provides RGB-only observations; on RoboCasa365, we obtain metric depth using a frozen
    \textbf{FoundationStereo (ViT-L)}~\citep{wen2025foundationstereo} estimator and run the exact same 2D-to-3D lifting and 3D-to-2D projection pipeline without modifying our framework.
    All training-free evaluations strictly forbid task-specific demonstrations, policy training, test-time parameter updates, and privileged simulator states.

    \paragraph{Backbones and Implementation Details.}
    To validate backbone-agnostic plug-and-play transfer, we deploy VLMotion on top of the open-source \textbf{RoboDawn} closed-loop agent harness~\citep{guo2026transferring} with two frozen VLM backbones under fixed
    reasoning budgets: \textbf{6.1-sol} (\texttt{max} reasoning effort) and \textbf{GPT6.3-Astra} (\texttt{high} reasoning effort).
    For \emph{Scene Grounding}, we use a frozen \textbf{SAM3}~\citep{carion2026sam} model to extract deduplicated object masks.
    At the start of each episode, zero-shot task memory $M_{\text{task}}$ is synthesized directly from the initial RGB observation and language instruction without demonstrations or prior rollouts, and
    remains strictly overridden by live visual and depth evidence during execution.
    Grounded 3D trajectory planning is invoked once at $t=1$ (with at most one geometric verification retry), while \emph{Active Visual Focus} attaches at most one visibility-scored local crop per turn at
    zero extra VLM calls.

    \paragraph{Baselines and Metrics.}
    Our primary controlled baseline is the \textbf{Native Closed-Loop VLM Agent} (RoboDawn) using the exact same frozen VLM backbone, reasoning effort, camera inputs, control interface, and 100-turn budget,
    cleanly isolating the contribution of VLMotion.
    On RoboTwin~2.0 (Hard), we additionally compare against eight end-to-end trained VLA policies evaluated on the identical 250-episode split as supervised references:
    $\pi_{0.5}$~\citep{intelligence2025pi_}, Abot-M0~\citep{yang2026abot}, X-WAM~\citep{guo2026unified}, X-VLA~\citep{zheng2026x}, Xiaomi-Robotics-0~\citep{cai2026xiaomi}, GalaxeaVLA~\citep{jiang2026galaxy},
    StarVLA~\citep{ye2026starvla}, and FastWAM~\citep{yuan2026fast}.

   \begin{table}[t]
    \centering
    \caption{\textbf{Main evaluation on RoboTwin~2.0 (Hard)} (50 fixed-base bimanual tasks, 5 seeds, 250 episodes).
    All baselines and VLM agents are evaluated on the identical 250-episode split.
    VLMotion consistently improves over the native RoboDawn agent across both frozen VLM backbones and outperforms all eight supervised VLA policies without robot demonstrations.}
    \label{tab:robotwin}
    \vskip 0.1in
    \footnotesize
    \renewcommand{\arraystretch}{1.12}
    \setlength{\tabcolsep}{4pt}
    \begin{tabular*}{\columnwidth}{@{\extracolsep{\fill}} l l r @{}}
    \toprule
    \textbf{Method} & \textbf{Base Model} & \textbf{SR (\%)} \\
    \midrule
    \multicolumn{3}{@{}l}{\textit{Supervised VLA Policies (with Demonstrations)}} \\
    \addlinespace[1.5pt]
    \quad Fast-WAM & Wan2.2 & 1.2 \\
    \quad StarVLA & StarVLA & 2.8 \\
    \quad GalaxeaVLA & PaliGemma-3B & 14.0 \\
    \quad Xiaomi-Robotics-0 & Qwen3-VL-4B & 19.2 \\
    \quad X-VLA & X-VLA-Pt & 22.8 \\
    \quad X-WAM & Wan2.2-TI2V-5B & 29.2 \\
    \quad ABot-M0 & Qwen3-VL-4B & 32.4 \\
    \quad $\pi_{0.5}$ & $\pi_{0.5}$ & 51.2 \\
    \midrule
    \multicolumn{3}{@{}l}{\textit{Training-Free VLM Agents (RoboDawn, Zero Demos)}} \\
    \addlinespace[1.5pt]
    \quad Native Agent & 6.1-sol (\texttt{max}) & 42.0 \\
    \quad \textbf{+ VLMotion (Ours)} & 6.1-sol (\texttt{max}) & \textbf{46.4} \\
    \addlinespace[3pt]
    \quad Native Agent & GPT6.3-Astra (\texttt{high}) & 75.6 \\
    \quad \textbf{+ VLMotion (Ours)} & GPT6.3-Astra (\texttt{high}) & \textbf{80.8} \\
    \bottomrule
    \end{tabular*}
    \vskip -0.1in
    \end{table}

    \begin{table}[t]
    \centering
    \caption{\textbf{Evaluation on RoboDojo} (42 fixed-base bimanual RGB-D tasks, 5 seeds, 210 episodes; RoboDawn harness).
    VLMotion consistently boosts both frozen VLM backbones, with larger gains on the stronger frontier model.}
    \label{tab:robodojo}
    \vskip 0.1in
    \small
    \renewcommand{\arraystretch}{1.14}
    \setlength{\tabcolsep}{4pt}
    \begin{tabular*}{\columnwidth}{@{\extracolsep{\fill}} l l r @{}}
    \toprule
    \textbf{Method} & \textbf{Backbone} & \textbf{SR (\%)} \\
    \midrule
    Native Agent & 6.1-sol (\texttt{max}) & 14.3 \\
    \textbf{+ VLMotion (Ours)} & 6.1-sol (\texttt{max}) & \textbf{17.6} \\
    \midrule
    Native Agent & GPT6.3-Astra (\texttt{high}) & 25.7 \\
    \textbf{+ VLMotion (Ours)} & GPT6.3-Astra (\texttt{high}) & \textbf{30.0} \\
    \bottomrule
    \end{tabular*}
    \vskip -0.1in
    \end{table}

        \begin{table*}[t]
    \centering
    \caption{\textbf{Comparison with the official RoboCasa365 leaderboard} (50 mobile single-arm RGB-only tasks: 34 Seen and 16 Unseen).
    Top-5 leaderboard scores are taken from the official RoboCasa365 benchmark, where \textbf{Seen (34)} is the task-weighted average of the 18 Atomic-Seen and 16 Composite-Seen tasks and \textbf{Unseen
    (16)} reports Composite-Unseen success.
    VLMotion plugs into the open-source HexaShell harness with frozen FoundationStereo (ViT-L) depth (5 seeds/task, 250 episodes), surpassing all leaderboard agents on both Seen and Unseen splits.}
    \label{tab:robocasa}
    \vskip 0.1in
    \small
    \renewcommand{\arraystretch}{1.14}
    \setlength{\tabcolsep}{5pt}
    \begin{tabular*}{\textwidth}{@{\extracolsep{\fill}} l l c r r r @{}}
    \toprule
    \textbf{Method} & \textbf{Backbone (Effort)} & \textbf{Type} & \textbf{Seen (34)} & \textbf{Unseen (16)} & \textbf{Overall (50)} \\
    \midrule
    \multicolumn{6}{@{}l}{\textit{Official RoboCasa365 Leaderboard Agents}} \\
    \addlinespace[1.5pt]
    \quad Opus 5.5 (RoboCasa Team) & Claude Opus 5.5 (\texttt{high}) & Agent & 29.9 & 24.1 & 28.0 \\
    \quad Astra 6.2 (RoboCasa Team) & GPT-6.2-Astra (\texttt{high}) & Agent & 58.0 & 61.1 & 59.0 \\
    \quad Cog-WM LHMM & GPT-6-Astra (\texttt{medium}) & Agent + WAM & 77.0 & 40.0 & 65.2 \\
    \quad HexaShell (Open-Source) & GPT-6.2-Astra (\texttt{xhigh}) & Agent & 77.6 & 76.1 & 77.1 \\
    \quad TermiAgent-RSI & GPT-6.3-Astra (\texttt{xhigh}) & Agent & 93.2 & 93.3 & 93.2 \\
    \midrule
    \textbf{VLMotion + HexaShell (Ours)} & GPT-6.3-Astra (\texttt{high}) & Agent & \textbf{97.1} & \textbf{97.5} & \textbf{97.2} \\
    \bottomrule
    \end{tabular*}
    \vskip -0.1in
    \end{table*}

        \subsection{Main Cross-Embodiment Benchmark Results}
    \label{sec:main_results}

    Tables~\ref{tab:robotwin}--\ref{tab:robocasa} summarize VLMotion's performance across all 142 tasks spanning fixed-base bimanual and mobile single-arm embodiments, two independent agent harnesses, and
    both RGB-D and RGB-only observations.

    \paragraph{RoboTwin~2.0 (Hard): Outperforming Native Agents and Supervised VLAs.}
    As shown in Table~\ref{tab:robotwin}, plugging VLMotion into the RoboDawn harness consistently improves over the native closed-loop agent across both frozen VLM backbones: raising success from 42.0\% to
    \textbf{46.4\%} (\textbf{+4.4} points) on 6.1-sol (\texttt{max}) and from 75.6\% to \textbf{80.8\%} (\textbf{+5.2} points) on GPT6.3-Astra (\texttt{high}).
    In stark contrast, end-to-end supervised VLA policies struggle heavily under randomized hard variations: seven of eight trained baselines remain below 33\% SR (ranging from 1.2\% for Fast-WAM to 32.4\%
    for ABot-M0), and the strongest supervised baseline, $\pi_{0.5}$, reaches 51.2\%.
    Without any robot demonstrations or policy adaptation, VLMotion with GPT6.3-Astra (\texttt{high}) surpasses $\pi_{0.5}$ by \textbf{+29.6} points, and even with the lighter 6.1-sol (\texttt{max}) backbone
    outperforms seven of the eight trained VLAs.

    \paragraph{RoboDojo: Scaling Positively with Stronger VLM Backbones.}
    Table~\ref{tab:robodojo} evaluates the same plug-and-play RoboDawn integration on the 42-task RoboDojo benchmark.
    VLMotion improves 6.1-sol (\texttt{max}) from 14.3\% to \textbf{17.6\%} (\textbf{+3.3} points) and GPT6.3-Astra (\texttt{high}) from 25.7\% to \textbf{30.0\%} (\textbf{+4.3} points).
    Across both RoboTwin~2.0 and RoboDojo, the absolute gain \emph{increases} as the underlying VLM becomes stronger (+4.4 $\rightarrow$ +5.2 on RoboTwin~2.0; +3.3 $\rightarrow$ +4.3 on RoboDojo),
    demonstrating that grounded 3D trajectory guidance and active local visual focus complement frontier VLM reasoning rather than merely patching a weak base model.

    \paragraph{RoboCasa365: Cross-Embodiment, Cross-Harness, and RGB-Only Transfer.}
    Table~\ref{tab:robocasa} compares VLMotion integrated into the open-source HexaShell harness against the top-five entries on the official RoboCasa365 leaderboard.
    Despite operating on a mobile single-arm embodiment with RGB-only camera streams (relying on frozen FoundationStereo ViT-L depth without hardware depth sensors), VLMotion achieves \textbf{97.1\%} on the
    34 Seen tasks and \textbf{97.5\%} on the 16 Unseen composite tasks, yielding \textbf{97.2\%} overall success.
    This surpasses the top official leaderboard entry, TermiAgent-RSI (93.2\% overall using GPT-6.3-Astra \texttt{xhigh}), by \textbf{+4.0} points overall and \textbf{+4.2} points on Unseen tasks, while
    improving over the official HexaShell leaderboard score (77.1\%) by \textbf{+20.1} points.
    Notably, whereas world-model hybrids such as Cog-WM LHMM suffer a sharp generalization drop from Seen (77.0\%) to Unseen tasks (40.0\%), VLMotion exhibits zero Seen-to-Unseen degradation (97.1\% vs.\
    97.5\%), confirming that lifting test-time RGB geometry into an editable 3D trajectory reference generalizes cleanly to novel multi-step compositions.

    \begin{table*}[t]
    \centering
    \caption{\textbf{Comprehensive ablations on the stratified 12-task RoboTwin~2.0 (Hard) subset} (5 seeds per task, 60 episodes per variant; GPT6.3-Astra \texttt{high}).
    All variants share identical initial scenes, the 100-turn budget, and zero extra VLM calls during closed-loop focusing.
    \textbf{Plan}: grounded 3D trajectory plan ($t=1$); \textbf{Mem.}: zero-shot task memory $M_{\text{task}}$; \textbf{Focus}: visual focusing (\checkmark\,=\,Active Visual Focus, \textit{Pass.}\,=\,passive
    plan-only cropping, --\,=\,global views only).
    Full VLMotion achieves the highest success rate (+10.0 points over Native Agent; +5.0 points over passive cropping) with the fewest interaction turns and lowest total token usage.
    $^{\dagger}$Token average computed over 55/60 episodes with complete usage logs.}
    \label{tab:ablations}
    \vskip 0.1in
    \small
    \renewcommand{\arraystretch}{1.14}
    \setlength{\tabcolsep}{4.5pt}
    \begin{tabular*}{\textwidth}{@{\extracolsep{\fill}} l c c c r r r r @{}}
    \toprule
    \textbf{Variant} & \textbf{Plan} & \textbf{Mem.} & \textbf{Focus} & \textbf{SR (\%)} & \textbf{Turns} & \textbf{Crops / Ep} & \textbf{Tokens (M)} \\
    \midrule
    \multicolumn{8}{@{}l}{\textit{Component Ablations}} \\
    \addlinespace[1.5pt]
    \quad Native Agent (RoboDawn) & -- & -- & -- & 58.3 & 55.1 & 0.0 & 1.30 \\
    \quad + Task Memory Only & -- & \checkmark & -- & 60.0 & 55.8 & 0.0 & 1.34 \\
    \quad + 3D Plan \& Memory (No Crop) & \checkmark & \checkmark & -- & 58.3 & 51.6 & 0.0 & 1.24 \\
    \quad + Active Visual Focus Only & -- & -- & \checkmark & 61.7 & 52.8 & 24.9 & 1.26 \\
    \quad Full VLMotion w/o Task Memory & \checkmark & -- & \checkmark & 56.7 & 52.7 & 49.5 & 1.29 \\
    \midrule
    \multicolumn{8}{@{}l}{\textit{Focusing Strategy \& Plan Representation}} \\
    \addlinespace[1.5pt]
    \quad Passive Plan-Only Cropping & \checkmark & \checkmark & \textit{Pass.} & 63.3 & 54.3 & 42.4 & 1.32 \\
    \quad Full VLMotion + Sync.\ Object Traj. & \checkmark & \checkmark & \checkmark & 60.0 & 55.2 & 49.4 & 1.35 \\
    \midrule
    \textbf{Full VLMotion (Ours)} & \checkmark & \checkmark & \checkmark & \textbf{68.3} & \textbf{48.0} & 45.7 & \textbf{1.15}$^{\dagger}$ \\
    \bottomrule
    \end{tabular*}
    \vskip -0.1in
    \end{table*}

        \begin{table}[t]
    \centering
    \caption{\textbf{Plan-perturbation robustness} (12 tasks $\times$ 5 seeds; GPT6.3-Astra \texttt{high}).
    Injecting a random-direction 3D offset $\|\boldsymbol{\delta}\|$ into the initial plan collapses open-loop execution, while VLMotion stays well above the native agent (58.3\%, 55.1 turns).}
    \label{tab:perturbation}
    \vskip 0.08in
    \footnotesize
    \renewcommand{\arraystretch}{1.1}
    \setlength{\tabcolsep}{3pt}
    \begin{tabular*}{\columnwidth}{@{\extracolsep{\fill}} l r r r @{}}
    \toprule
     & \textbf{Open-Loop} & \multicolumn{2}{c}{\textbf{VLMotion (Ours)}} \\
    \cmidrule(lr){3-4}
    \textbf{Offset} $\|\boldsymbol{\delta}\|$ & \textbf{SR (\%)} & \textbf{SR (\%)} & \textbf{Turns} \\
    \midrule
    0\,cm & 8.3 & \textbf{68.3} & \textbf{48.0} \\
    3\,cm & 5.0 & 66.7 & 53.8 \\
    6\,cm & 3.3 & 65.0 & 52.3 \\
    \midrule
    Native Agent & -- & 58.3 & 55.1 \\
    \bottomrule
    \end{tabular*}
    \vskip -0.1in
    \end{table}

    \subsection{Ablation Studies and Mechanism Analysis}
    \label{sec:ablations}

    To dissect each design choice without ceiling saturation---18 of 50 RoboTwin~2.0 (Hard) tasks already reach 5/5 for both the native agent and VLMotion under GPT6.3-Astra (\texttt{high})---we conduct
    controlled ablations on a stratified 12-task subset spanning four skill categories: precision contact, bimanual coordination and handoff, articulated/confined manipulation, and long-horizon stacking (5
    seeds per task, 60 episodes per variant).

    \paragraph{Synergy of 3D Planning, Task Memory, and Active Focus.}
    Table~\ref{tab:ablations} (top) isolates the contribution of each module.
    First, adding zero-shot task memory alone (\emph{+ Task Memory Only}) produces only a marginal gain (+1.7 points, 58.3\% $\rightarrow$ 60.0\%) while slightly increasing turns (55.1 $\rightarrow$ 55.8)
    and total tokens (1.30M $\rightarrow$ 1.34M), confirming that VLMotion's gains are not driven by prompt engineering.
    Second, global 3D trajectory guidance and active local perception exhibit strong super-additive synergy: adding the 3D plan and memory without local crops (\emph{+ 3D Plan \& Memory}) reduces turns (55.1
    $\rightarrow$ 51.6) by steering the arms into the right workspace region, yet leaves success unchanged (58.3\%) because global views lack sub-centimeter contact detail; conversely, \emph{Active Visual
    Focus Only} raises success by +3.3 points (61.7\%) but lacks global metric structure.
    Combining both in full VLMotion yields a super-additive jump to \textbf{68.3\%} (\textbf{+10.0} points overall, including \textbf{+20.0} points on both precision-contact and bimanual-coordination tasks)
    while achieving the fewest interaction turns (\textbf{48.0}, \textbf{$-$12.8\%}) and lowest total token usage (\textbf{1.15M}, \textbf{$-$11.0\%}) despite the initial planning call and local
    crops---directly quantifying the transition from reactive retries to plan-guided refinement (Figure~\ref{fig:intro_paradigm}).
    Third, removing $M_{\text{task}}$ from full VLMotion drops success to 56.7\%, showing that qualitative strategy priors are essential to steer the single-call 3D planner toward feasible grasp and approach
    configurations.

    \paragraph{Active vs.\ Passive Focusing and Plan Representation.}
    Table~\ref{tab:ablations} (bottom) evaluates two key design choices under the exact same single-call 3D plan and zero extra VLM calls during closed-loop execution.
    First, mechanically cropping around active plan waypoints at every turn (\emph{Passive Plan-Only Cropping}) improves success over global views alone (58.3\% $\rightarrow$ 63.3\%), yet increases turns
    (51.6 $\rightarrow$ 54.3) and token usage (1.24M $\rightarrow$ 1.32M) because unsteered crops lose relevance once execution deviates from the initial trajectory.
    By contrast, language-steered \emph{Active Visual Focus} directs calibrated 3D-to-2D crops to the exact contact region needed at each turn, boosting success by another \textbf{+5.0} points (68.3\%) while
    cutting turns by \textbf{11.6\%} (54.3 $\rightarrow$ 48.0) and total tokens by \textbf{12.6\%} (1.32M $\rightarrow$ 1.15M).
    Second, explicitly appending a step-synchronized predicted 3D object trajectory alongside every arm waypoint (\emph{+ Sync.\ Object Traj.}) degrades success from 68.3\% to 60.0\% and raises turns (48.0
    $\rightarrow$ 55.2) and tokens (1.15M $\rightarrow$ 1.35M), with the steepest drop on precision-contact tasks (73.3\% $\rightarrow$ 40.0\%).
    Once physical contact deviates from pre-execution rigid-body assumptions, dense predicted object coordinates act as stale context that distracts the agent from live visual cues; keeping rigid-body object
    tracking \emph{internal} to 3D compilation while exposing compact end-effector waypoints and relying on live \emph{Focused View} proves substantially cleaner and more effective.

    \begin{figure*}[t]
    \centering
        \caption{\textbf{Representative real-robot deployments of VLMotion without demonstrations or fine-tuning.}
    Three physical scenarios spanning object transfer and articulated drawer opening:
    (a)~placing a can into a basket,
    (b)~placing a watermelon toy into a basket amid clutter, and
    (c)~opening a drawer in standard placement.
    Column~1 shows an external overview photograph for visualization; Columns~2--5 show execution frames from the calibrated wrist-mounted RGB-D camera across approach, grasp, transport/pull, and completion.
    Full hardware specifications, hand-eye calibration accuracy, and all nine physical configurations are provided in Appendix~\ref{app:real_robot}.}
    \label{fig:realworld_main}
    \includegraphics[width=\textwidth]{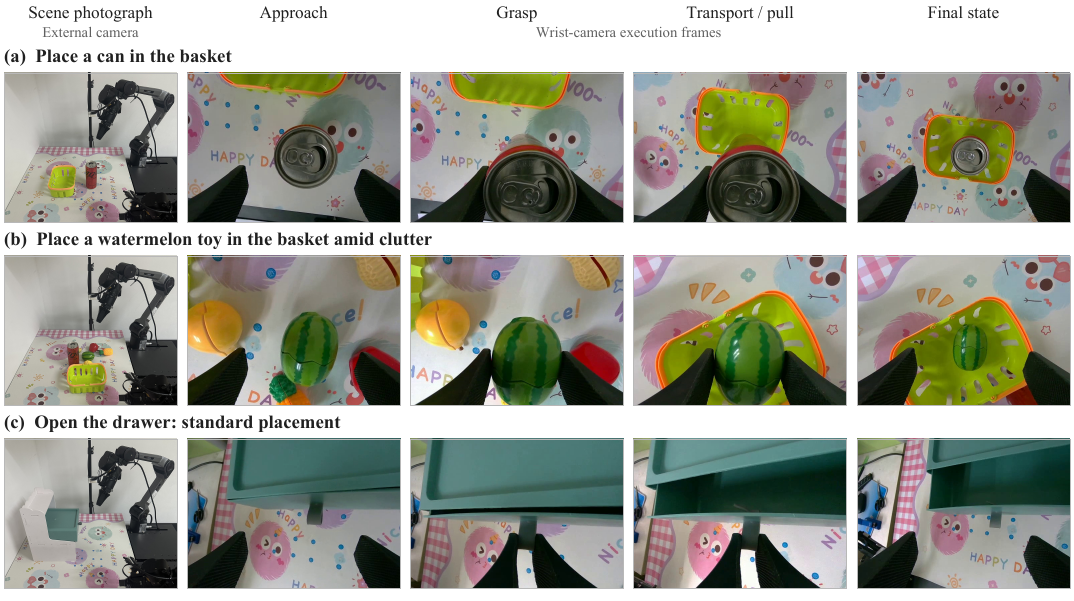}
    \end{figure*}

    \paragraph{Robustness to Imperfect Initial 3D Plans.}
    To verify that VLMotion treats its initial 3D trajectory as an \emph{editable geometric reference} rather than a brittle open-loop commitment, we inject fixed-magnitude random-direction 3D translation
    offsets ($\|\boldsymbol{\delta}\| \in \{0, 3, 6\}$\,cm) into all planned waypoints and 3D landmarks (clamped above tabletop height) while leaving live RGB-D observations unperturbed.
    As shown in Table~\ref{tab:perturbation}, open-loop execution of the identical plans succeeds on only 8.3\% of episodes at 0\,cm and collapses to 5.0\% (3\,cm) and 3.3\% (6\,cm).
    In sharp contrast, VLMotion degrades gracefully from \textbf{68.3\%} (0\,cm, 48.0 turns) to \textbf{66.7\%} (3\,cm, 53.8 turns) and \textbf{65.0\%} (6\,cm, 52.3 turns), spending only 4--6 extra turns to
    visually correct centimeter-scale offsets.
    Notably, even under a severe 6\,cm systematic offset, VLMotion still outperforms the native closed-loop agent (58.3\%, 55.1 turns) by \textbf{+6.7} points with fewer turns, confirming that even imperfect
    global trajectory guidance substantially accelerates closed-loop manipulation.

    \subsection{Real-Robot Validation}
    \label{sec:real_robot}

    To evaluate physical transfer beyond simulation, we deploy VLMotion zero-shot and fully autonomously on a 6-DoF tabletop AgileX PiPER~X arm equipped with a calibrated eye-in-hand Intel RealSense D405
    RGB-D camera, with zero demonstrations, fine-tuning, or human intervention (hardware and hand-eye calibration details in Appendix~\ref{app:real_robot}).
    Figure~\ref{fig:realworld_main} presents three representative physical executions.
    In canonical object transfer (Figure~\ref{fig:realworld_main}a), VLMotion accurately localizes a metallic cylindrical can from real RGB-D observations and completes a clean grasp-and-place into the
    basket.
    In cluttered tabletop manipulation (Figure~\ref{fig:realworld_main}b), it isolates and grasps an irregular watermelon toy surrounded by nearby distractors without disturbing neighboring objects before
    depositing it accurately into the target basket.
    In articulated manipulation (Figure~\ref{fig:realworld_main}c), the same training-free framework transitions seamlessly from pick-and-place to handle alignment and directed linear pulling to open a
    physical drawer.
    Across nine physical configurations in total---three basket-placement layouts (peanut toy, watermelon toy, and can) and six drawer-opening variations spanning rotated poses, elevated handle heights,
    clutter placed on top, and an unseen white drawer (Appendix~\ref{app:real_robot})---VLMotion consistently succeeds despite real RGB-D sensor noise and millimeter-scale calibration residuals,
    corroborating our simulation findings on closed-loop robustness to imperfect initial geometry.

    \section{Conclusion}
    \label{sec:conclusion}

    We presented \textbf{VLMotion}, a training-free, plug-and-play framework that shifts frozen closed-loop VLM agents from reactive step-by-step control to \emph{plan-guided closed-loop refinement} via a
    single-call grounded 3D trajectory plan and zero-extra-call \emph{Active Visual Focus}.
    Across 142 tasks spanning two embodiments and two agent harnesses, VLMotion improves native closed-loop agents by \textbf{+5.2} points on RoboTwin~2.0 (Hard, 80.8\%) and \textbf{+4.3} points on RoboDojo
    (30.0\%), reaches \textbf{97.2\%} overall (\textbf{97.5\%} unseen) on RGB-only RoboCasa365, and transfers autonomously to a physical robot.
    Ablations confirm super-additive module synergy (+10.0 points with fewer turns and tokens) and strong closed-loop recovery under 6\,cm plan offsets (65.0\% vs.\ 3.3\% open-loop).

\bibliography{example_paper}
\bibliographystyle{icml2027}

\newpage
\appendix
\onecolumn
       \section{Real-Robot Hardware Specification and Extended Deployments}
    \label{app:real_robot}

\begin{figure*}[t]
    \centering
    \includegraphics[page=1,width=\textwidth]{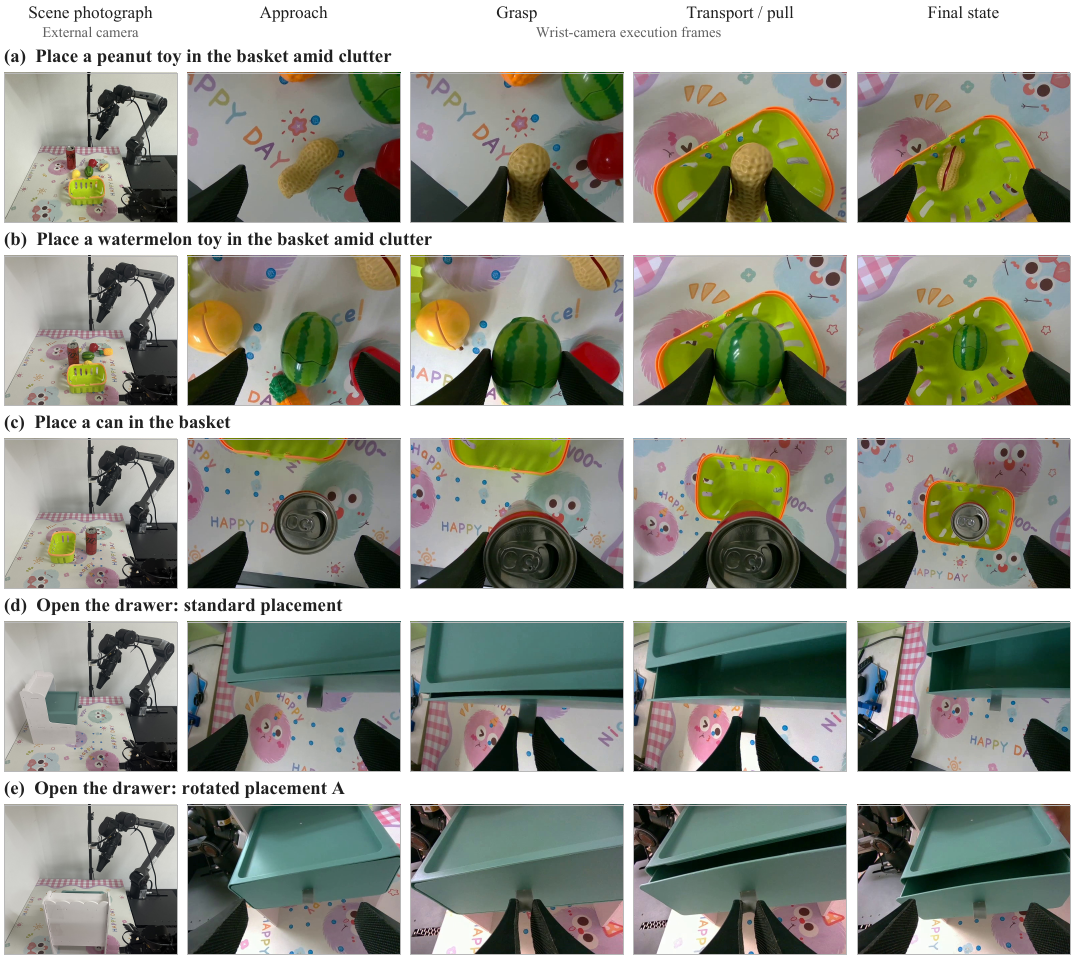}
    \caption{\textbf{Extended real-robot deployments (Part 1: configurations a--e).}
    Three basket-placement scenarios (peanut toy amid clutter, watermelon toy amid clutter, and canonical can) and two drawer-opening layouts (standard placement and rotated placement A).}
    \label{fig:realworld_ext_1}
    \end{figure*}

\begin{figure*}[t]
    \centering
    \includegraphics[page=2,width=\textwidth]{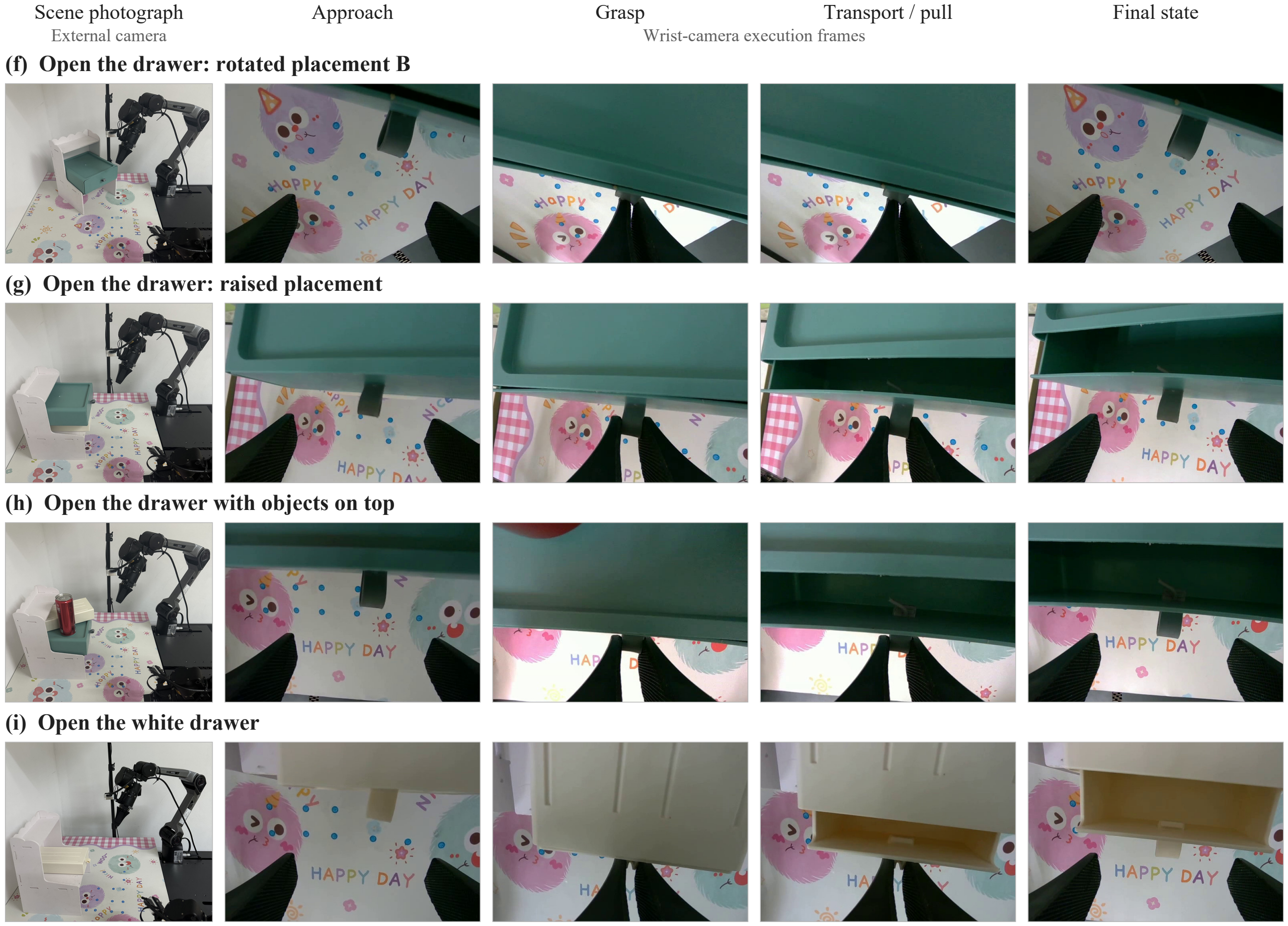}
    \caption{\textbf{Extended real-robot deployments (Part 2: configurations f--i).}
    Four additional drawer-opening variations testing rotated placement B, elevated handle height, top clutter, and appearance/material change (white drawer).}
    \label{fig:realworld_ext_2}
    \end{figure*}

    \paragraph{Hardware and Eye-in-Hand Calibration.}
    Real-world deployments are conducted on a 6-DoF tabletop bimanual manipulator (AgileX PiPER~X) fitted with a parallel-jaw gripper (70\,mm open width, 1\,mm closed width, and a nominal 144\,mm
    tool-center-point offset along the joint-6 $z$-axis), executing single-arm pick-and-place and drawer-opening tasks with the right arm.
    Perception uses a single wrist-mounted Intel RealSense D405 RGB-D camera in an eye-in-hand configuration.
    To calibrate the camera-to-end-effector transform, we fix a $7 \times 5$ ChArUco board (30\,mm square size) on the tabletop, collect synchronized RGB images and end-effector poses across varied arm
    configurations, estimate board-to-camera poses via \texttt{solvePnP}, and solve the eye-in-hand transform with OpenCV's \texttt{calibrateHandEye} using the Daniilidis dual-quaternion solver.
    Over 12 valid pose samples, calibration achieves 4.60\,mm translation RMSE, 1.55$^{\circ}$ rotation RMSE, and 0.258\,px median reprojection error.
    At runtime, camera-frame 3D points are transformed into the robot base frame via live end-effector kinematics.
    Table~\ref{tab:real_robot_spec} summarizes these specifications, and Figures~\ref{fig:realworld_ext_1}--\ref{fig:realworld_ext_2} show all nine autonomous physical execution sequences without human
    intervention.

    \begin{table}[h]
    \centering
    \caption{\textbf{Real-robot hardware and eye-in-hand calibration specification.}}
    \label{tab:real_robot_spec}
    \vskip 0.1in
    \small
    \renewcommand{\arraystretch}{1.12}
    \setlength{\tabcolsep}{4pt}
    \begin{tabular*}{\columnwidth}{@{\extracolsep{\fill}} l r @{}}
    \toprule
    \textbf{Component / Metric} & \textbf{Specification} \\
    \midrule
    Manipulator & AgileX PiPER~X (6-DoF, dual-arm platform) \\
    Active arm & Right arm (single-arm execution) \\
    Gripper & Parallel-jaw (open 70\,mm / closed 1\,mm) \\
    TCP offset & Nominal +144\,mm along joint-6 $z$-axis \\
    RGB-D sensor & Wrist-mounted Intel RealSense D405 \\
    Calibration setup & Eye-in-hand, $7\times5$ ChArUco (30\,mm) \\
    Calibration solver & \texttt{solvePnP} + Daniilidis (\texttt{calibrateHandEye}) \\
    Valid pose samples & 12 \\
    Translation RMSE & 4.60\,mm \\
    Rotation RMSE & 1.55$^{\circ}$ \\
    Median reprojection error & 0.258\,px \\
    \bottomrule
    \end{tabular*}
    \vskip -0.1in
    \end{table}

\end{document}